\documentclass[11pt]{article}

\usepackage[final,nohyperref]{acl}

\usepackage{latexsym}
\usepackage[T2A,T1]{fontenc}
\usepackage[utf8]{inputenc}
\usepackage{times}
\usepackage{inconsolata}
\newcommand{\tj}[1]{{\fontencoding{T2A}\fontfamily{cmr}\selectfont #1}}
\DeclareUnicodeCharacter{04E2}{\={\CYRI}}
\DeclareUnicodeCharacter{04E3}{\={\cyri}}
\DeclareUnicodeCharacter{04EE}{\={\CYRU}}
\DeclareUnicodeCharacter{04EF}{\={\cyru}}
\usepackage{microtype}
\usepackage{graphicx}
\usepackage{booktabs}
\usepackage{enumitem}
\setlist{nosep,leftmargin=*}

\newcommand{\EfiveLawRten}{80.2}

\newcommand{\EfiveTaxRten}{82.6}

\newcommand{\EfiveBelTgRone}{79.1}

\newcommand{\EfiveBelKkRone}{82.4}

\newcommand{\EfiveBelUzRone}{86.0}

\newcommand{\EfiveBelKyRone}{84.4}

\newcommand{\EfiveWikiKkRone}{93.6}

\newcommand{\EfiveWikiUzRone}{89.6}

\newcommand{\EfiveWikiKyRone}{86.0}

\newcommand{\EfiveTitleUzRone}{96.6}

\newcommand{\EfiveTitleKyRone}{95.6}

\newcommand{\BgeLawRten}{77.6}

\newcommand{\BgeBelTgRone}{65.8}

\newcommand{\BgeBelKkRone}{84.6}

\newcommand{\BgeBelUzRone}{85.0}

\newcommand{\BgeBelKyRone}{85.1}

\newcommand{\EfTgLawRten}{93.6}
\newcommand{\EfTgLawRone}{68.8}

\newcommand{\EfTgTaxRten}{94.5}

\newcommand{\EfTgWikiRten}{97.4}

\newcommand{\EfTgBelTgRten}{95.2}
\newcommand{\EfTgBelTgRone}{83.6}

\newcommand{\EfTgBelKkRone}{85.4}

\newcommand{\EfTgBelUzRone}{86.6}

\newcommand{\EfTgBelKyRone}{85.7}

\newcommand{\EfTgWikiKkRone}{92.8}

\newcommand{\EfTgWikiUzRone}{88.6}

\newcommand{\EfTgWikiKyRone}{88.8}

\newcommand{\EfTgTitleUzRone}{95.6}

\newcommand{\EfTgTitleKyRone}{94.4}

\newcommand{\EfTgRuRten}{98.6}
\newcommand{\EfTgRuRone}{90.2}

\newcommand{\EfTgEnRten}{98.9}
\newcommand{\EfTgEnRone}{91.1}

\newcommand{\ArmALawRten}{93.5}
\newcommand{\ArmALawRone}{68.0}

\newcommand{\ArmATaxRten}{93.6}

\newcommand{\ArmAWikiRten}{97.0}

\newcommand{\ArmABelTgRten}{94.9}
\newcommand{\ArmABelTgRone}{82.7}

\newcommand{\ArmABelKkRten}{96.0}
\newcommand{\ArmABelKkRone}{84.4}
\newcommand{\ArmABelKkLo}{94.8}
\newcommand{\ArmABelKkHi}{97.3}
\newcommand{\ArmABelUzRten}{96.6}
\newcommand{\ArmABelUzRone}{83.3}
\newcommand{\ArmABelUzLo}{95.1}
\newcommand{\ArmABelUzHi}{97.7}

\newcommand{\ArmABelKyRone}{80.6}

\newcommand{\ArmAWikiKkRone}{92.8}

\newcommand{\ArmAWikiUzRone}{91.2}

\newcommand{\ArmAWikiKyRone}{87.8}

\newcommand{\ArmATitleUzRone}{98.0}

\newcommand{\ArmATitleKyRone}{96.8}

\newcommand{\ArmARuRten}{98.7}
\newcommand{\ArmARuRone}{89.6}

\newcommand{\ArmAEnRten}{98.9}
\newcommand{\ArmAEnRone}{90.7}

\newcommand{\ArmBLawRten}{93.9}
\newcommand{\ArmBLawRone}{68.2}

\newcommand{\ArmBTaxRten}{93.6}

\newcommand{\ArmBWikiRten}{97.0}

\newcommand{\ArmBBelTgRten}{95.8}
\newcommand{\ArmBBelTgRone}{83.0}

\newcommand{\ArmBBelKkRten}{96.4}
\newcommand{\ArmBBelKkRone}{85.0}
\newcommand{\ArmBBelKkLo}{95.2}
\newcommand{\ArmBBelKkHi}{97.7}
\newcommand{\ArmBBelUzRten}{96.2}
\newcommand{\ArmBBelUzRone}{83.6}
\newcommand{\ArmBBelUzLo}{94.9}
\newcommand{\ArmBBelUzHi}{97.4}

\newcommand{\ArmBBelKyRone}{81.1}

\newcommand{\ArmBWikiKkRone}{92.6}

\newcommand{\ArmBWikiUzRone}{91.4}

\newcommand{\ArmBWikiKyRone}{86.2}

\newcommand{\ArmBTitleUzRone}{97.8}

\newcommand{\ArmBTitleKyRone}{97.4}

\newcommand{\ArmBRuRten}{98.4}
\newcommand{\ArmBRuRone}{90.7}

\newcommand{\ArmBEnRten}{99.1}
\newcommand{\ArmBEnRone}{91.7}

\newcommand{\GemTgBelTgRone}{76.6}

\newcommand{\GemTgBelKkRone}{64.4}

\newcommand{\GemTgBelUzRone}{68.9}

\newcommand{\GemTgBelKyRone}{65.7}

\newcommand{\GemBelTgRone}{77.7}

\newcommand{\GemBelKkRone}{75.2}

\newcommand{\GemBelUzRone}{75.8}

\newcommand{\GemBelKyRone}{75.4}

\newcommand{\AVsTgBelKkRoneAbs}{1.0}

\newcommand{\BVsTgBelKkRoneAbs}{0.4}

\newcommand{\GemVsGemTgBelKkRoneAbs}{10.8}

\newcommand{\AVsTgBelUzRtenAbs}{0.6}

\newcommand{\AVsTgBelUzRoneAbs}{3.3}

\newcommand{\BVsTgBelUzRoneAbs}{3.0}

\newcommand{\AVsBgeBelUzRoneAbs}{1.7}

\newcommand{\BVsBgeBelUzRoneAbs}{1.4}

\newcommand{\GemVsBBelUzRoneAbs}{7.8}

\newcommand{\GemVsGemTgBelUzRoneAbs}{6.9}

\newcommand{\TgVsGemTgBelUzRoneAbs}{17.7}

\newcommand{\AVsTgBelKyRtenAbs}{1.8}

\newcommand{\AVsTgBelKyRoneAbs}{5.1}

\newcommand{\BVsTgBelKyRoneAbs}{4.6}

\newcommand{\AVsBgeBelKyRoneAbs}{4.5}

\newcommand{\BVsBgeBelKyRoneAbs}{4.0}

\newcommand{\GemVsBBelKyRoneAbs}{5.7}

\newcommand{\GemVsGemTgBelKyRoneAbs}{9.7}

\newcommand{\TgVsGemTgBelKyRoneAbs}{20.0}

\newcommand{\AVsTgWikiUzRoneAbs}{2.6}

\newcommand{\AVsTgWikiKyRoneAbs}{1.0}

\newcommand{\EfiveBelMeanRone}{83.0}
\newcommand{\BgeBelMeanRone}{80.1}
\newcommand{\EfTgBelMeanRone}{85.3}
\newcommand{\ArmABelMeanRone}{82.8}
\newcommand{\ArmBBelMeanRone}{83.2}
\newcommand{\GemTgBelMeanRone}{68.9}
\newcommand{\GemBelMeanRone}{76.0}

\newcommand{\ABSetCount}{14}
\newcommand{\ABMaxDiffRten}{0.9}
\newcommand{\ABMaxDiffRone}{1.6}
\newcommand{\PctGemTitle}{7}
\newcommand{\MtebEfiveBelKkRone}{82.9}
\newcommand{\MtebEfiveBelKyRone}{83.9}
\newcommand{\MtebEfiveBelTgRone}{76.7}
\newcommand{\MtebEfiveBelUzRone}{86.3}
\newcommand{\MtebBgeBelKkRone}{84.0}
\newcommand{\MtebBgeBelKyRone}{84.7}
\newcommand{\MtebBgeBelTgRone}{64.7}
\newcommand{\MtebBgeBelUzRone}{84.9}
\newcommand{\MtebMaxDiff}{2.4}
\newcommand{\NLawQ}{1,000}
\newcommand{\NLawCorpus}{72,920}
\newcommand{\NTaxQ}{109}

\newcommand{\NWikiQ}{500}

\newcommand{\NBelTgQ}{900}
\newcommand{\NBelTgCorpus}{488}

\newcommand{\NWikiKkQ}{500}

\newcommand{\NWikiUzQ}{500}

\newcommand{\NTitleUzQ}{500}
\newcommand{\NTitleUzCorpus}{30,000}

\newcommand{\NUzArticles}{139,557}
\newcommand{\NUzHeld}{6,966}
\newcommand{\NKyArticles}{55,844}
\newcommand{\NKyHeld}{2,762}
\newcommand{\ArmsMatch}{identical}
\newcommand{\NCaKk}{45,000}
\newcommand{\NCaUzLat}{25,000}
\newcommand{\NCaUzCyr}{20,000}
\newcommand{\NCaKy}{45,000}
\newcommand{\NCaAll}{135,000}
\newcommand{\NATotal}{214,904}

\newcommand{\PctACa}{63}
\newcommand{\StepsA}{430}
\newcommand{\NATgLaw}{13,188}
\newcommand{\NATgTax}{257}
\newcommand{\NATgWeb}{14,996}
\newcommand{\NATgWiki}{5,280}
\newcommand{\NATgSvc}{3,935}
\newcommand{\NAReplayEn}{24,993}
\newcommand{\NAReplayRu}{17,255}
\newcommand{\NBTotal}{370,140}

\newcommand{\PctBCa}{36}
\newcommand{\StepsB}{732}
\newcommand{\NBTgLaw}{52,758}
\newcommand{\NBTgTax}{1,033}
\newcommand{\NBTgWeb}{59,985}
\newcommand{\NBTgWiki}{21,123}
\newcommand{\NBTgSvc}{15,744}
\newcommand{\NBReplayEn}{49,987}
\newcommand{\NBReplayRu}{34,510}
\newcommand{\PctATitle}{42}
\newcommand{\StepRatio}{1.7}
\newcommand{\StepsTg}{466}
\newcommand{\StepsAPlusTg}{896}
\newcommand{\PctCaWithNeg}{98}
\newcommand{\LossAFirst}{0.31}

\newcommand{\LossBFirst}{5.11}

\newcommand{\AbortLastStep}{110}
\newcommand{\AbortTotalSteps}{484}
\newcommand{\NTitleUzTemplated}{500}
\newcommand{\NWikiUzLat}{499}
\newcommand{\SmallCutB}{0.6}
\newcommand{\NMtebAboveTg}{13}

\newcommand{\NMtebAboveSmallTg}{0}

\newcommand{\MtebTopTgRone}{91.8}

\newcommand{\NMtebAboveKk}{10}

\newcommand{\NMtebAboveSmallKk}{0}

\newcommand{\MtebTopKkRone}{92.2}

\newcommand{\NMtebAboveUz}{15}

\newcommand{\NMtebAboveSmallUz}{2}

\newcommand{\MtebTopUzRone}{92.0}
\newcommand{\SmallAboveUzList}{intfloat/multilingual-e5-large-instruct (86.3), BAAI/bge-m3 (84.9)}
\newcommand{\NMtebAboveKy}{21}

\newcommand{\NMtebAboveSmallKy}{6}

\newcommand{\MtebTopKyRone}{90.8}
\newcommand{\SmallAboveKyList}{BAAI/bge-m3 (84.7), jinaai/jina-embeddings-v3 (84.4), intfloat/multilingual-e5-large-instruct (83.9), Snowflake/snowflake-arctic-embed-l-v2.0 (82.8), nomic-ai/nomic-embed-text-v2-moe (82.6), manu/bge-m3-custom-fr (81.8)}
\newcommand{\MtebCommit}{62d67f4a05}
\newcommand{\NMtebModels}{194}
\newcommand{\ArmParamsM}{560}
\newcommand{\MtebTopMinRone}{90.8}
\newcommand{\MtebTopMaxRone}{92.2}
\newcommand{\NMtebAboveNoSizeMin}{3}
\newcommand{\NMtebAboveNoSizeMax}{8}
\newcommand{\MtebBgeKkBelowAAbs}{0.4}
\newcommand{\MtebBgeKkBelowBAbs}{1.0}
\newcommand{\ArmAOldWikiKkRone}{88.8}
\newcommand{\ArmAOldWikiKkRten}{99.0}
\newcommand{\ArmBOldWikiKkRone}{91.8}
\newcommand{\ArmBOldWikiKkRten}{99.0}
\newcommand{\ABOldWikiKkOverlap}{overlap}
\newcommand{\ABOldWikiKkRoneAbs}{3.0}
\newcommand{\ColabGpuKk}{T4}

\newcommand{\ColabMaxAnchorDiff}{0.8}
\newcommand{\NCommKk}{6}
\newcommand{\NCommKkBelowArms}{5}

\newcommand{\KazEmbRone}{86.0}

\newcommand{\KazEmbParamsM}{1,695}

\newcommand{\ArmAVsKazEmbRoneAbs}{1.6}
\newcommand{\ArmBVsKazEmbOverlap}{overlap}
\newcommand{\ArmBVsKazEmbRoneAbs}{1.0}
\newcommand{\DarmmMultiRone}{81.0}

\newcommand{\ArmAVsDarmmMultiRoneAbs}{3.4}

\newcommand{\ArmAVsKkEfiveRagOverlap}{do not overlap}
\newcommand{\ArmAVsKkEfiveRagRoneAbs}{11.8}

\newcommand{\NCommUz}{7}
\newcommand{\NCommUzBelowArms}{6}

\newcommand{\UzBgeLegalRone}{83.9}

\newcommand{\ArmBVsUzBgeLegalRoneAbs}{0.3}
\newcommand{\UzEfiveDovudRone}{79.6}

\newcommand{\UzEfiveDovudParamsM}{278}
\newcommand{\ArmAVsUzEfiveDovudOverlap}{overlap}
\newcommand{\ArmAVsUzEfiveDovudRoneAbs}{3.7}

\newcommand{\ArmAVsUzEfiveSmallRoneAbs}{11.3}

\newcommand{\UzBgeCyrRone}{51.8}

\newcommand{\FOneAxisMin}{60}

\newcommand{\ModelName}{Saidzoda-CA-E5-Large}

\title{\ModelName:\\Two Ways to Add Kazakh, Uzbek and Kyrgyz to a Tajik Embedder}

\author{Tohir Saidzoda \and Madina Abdusalomzoda \and Nekruz Maxudov \\
  \textbf{Bedil Karimov} \and \textbf{Abubakr Abdullozoda} \and \textbf{Amin Jalilov} \\
  \textbf{Jonibek Kishvarov} \and \textbf{Faroiz Bobokhon} \and \textbf{Aibek Shokanuly} \\
  \textbf{Rahmonali Sharopov} \and \textbf{Mariyamkhon Shodyeva} \and \textbf{Samir Navruzzoda} \\
  Saidzoda AI Lab, Saidzoda Engineering Company, Dushanbe, Tajikistan \\
  \texttt{tohir@saidzoda.com}}

\usepackage{fancyhdr}
\fancypagestyle{plain}{\fancyhf{}\fancyhead[L]{\fontsize{20}{24}\selectfont\textbf{Saidzoda AI Lab}}\fancyfoot[C]{\thepage}}
\begin{document}
\maketitle
\thispagestyle{plain}

\begin{abstract}
To extend a Tajik text embedder to Kazakh, Uzbek and Kyrgyz, one can continue training the Tajik model on the new languages, or train the released base model on all four languages at once.
We compare the two on multilingual-e5-large-instruct (560M), starting from our Saidzoda-Tajik-E5-Large: arm A continues the Tajik model on \NCaAll{} Kazakh, Uzbek and Kyrgyz pairs with a quarter of the Tajik pairs and half of the English and Russian replay (\NATotal{} pairs, \StepsA{} steps), and arm B trains the base model on the same new pairs with all the Tajik and replay pairs (\NBTotal{} pairs, \StepsB{} steps).
Apart from our own earlier EmbeddingGemma model, we know of no retrieval embedder trained and evaluated for Tajik, Kazakh, Uzbek and Kyrgyz together.
We could not distinguish the two arms: their recall@10 intervals overlap on all \ABSetCount{} test sets and differ by at most \ABMaxDiffRten{} points, and both keep the Tajik scores of the Tajik model; so arm A reaches the same place in fewer steps when a Tajik model already exists.
Both arms gain on Uzbek and Kyrgyz Wikipedia test sets built like their training questions, but on Belebele their recall@1 is below that of the Tajik model in Uzbek (\EfTgBelUzRone{} to \ArmABelUzRone) and Kyrgyz (\EfTgBelKyRone{} to \ArmABelKyRone{} for arm A), while recall@10 stays within its intervals.
Possible causes, none tested, are the title-style Uzbek and Kyrgyz training questions, the smaller Tajik share and the shift to Belebele's news and travel passages.
At recall@1 the released BGE-M3 is ahead of both arms on Uzbek and Kyrgyz Belebele by \BVsBgeBelUzRoneAbs{} to \AVsBgeBelKyRoneAbs{} points.
Of the \NMtebModels{} models with a published MTEB score on these tests, \NMtebAboveKk{} (Kazakh) to \NMtebAboveKy{} (Kyrgyz) score higher than the better arm, and our same-size Tajik E5 model is above both arms in all four.
Of \NCommKk{} Kazakh and \NCommUz{} Uzbek embedders shared on Hugging Face that we scored, one per language scores higher at recall@1, by \ArmBVsUzBgeLegalRoneAbs{} to \ArmAVsKazEmbRoneAbs{} points, within overlapping recall@10 intervals.

\end{abstract}

\section{Introduction}

Our earlier report fine-tuned multilingual-e5-large-instruct \citep{wang2024me5} for Tajik retrieval \citep{saidzoda2026e5}.
A retrieval system for Central Asia also needs Kazakh, Uzbek and Kyrgyz, and the question this report asks is practical: once a Tajik embedder exists, should the other languages be added by training on top of it, or should one train the released base model on all four languages at once?
The first reuses the Tajik model and needs fewer steps; the second treats the four languages equally from the start.

We trained both, with the same new-language pairs and the same recipe as the Tajik model.
Arm A continues our Tajik model on the Kazakh, Uzbek and Kyrgyz pairs, with a quarter of the Tajik pairs to keep Tajik and half of the English and Russian replay.
Arm B starts from the released model and trains on the same new pairs together with all the Tajik and replay pairs of the Tajik model.

What is new here is threefold. To our knowledge, the only earlier retrieval embedder trained and evaluated for Tajik, Kazakh, Uzbek and Kyrgyz together is our own smaller EmbeddingGemma model \citep{saidzoda2026caembgemma}; the two models of this report are the first larger ones (Section~\ref{sec:languages}). They give a measured answer to a choice that anyone adding languages to an existing embedder faces: continue the single-language model, or start again from the base model. And they show that gains on test sets built like the training questions did not carry over to Belebele in Uzbek and Kyrgyz, a warning for reports that test only on generated questions.

Our contributions are:
\begin{enumerate}
\item \textbf{A comparison of two practical recipes} on one model with the same new-language pairs and training settings; the arms differ in starting point, Tajik and replay share, total size and number of steps (Sections~\ref{sec:data} to~\ref{sec:results}).
\item \textbf{No measurable difference between the arms.} We could not distinguish them on any of the test sets we report, and found no sign that arm B's extra data helped, so training on top of an existing Tajik model needs fewer steps for the same result (Section~\ref{sec:results}).
\item \textbf{A drop on Belebele.} Both arms gain on test sets built like their training questions but lose first-hit accuracy on Belebele in Uzbek and Kyrgyz; we discuss possible causes, none of which we tested (Section~\ref{sec:discussion}).
\item \textbf{Position against published and shared models.} On each language's Belebele test, \NMtebAboveKk{} to \NMtebAboveKy{} of \NMtebModels{} models with a published MTEB score are above the better arm, and of the Kazakh and Uzbek embedders shared on Hugging Face that we scored, one per language scores higher at recall@1, within overlapping recall@10 intervals; in Tajik and Kazakh no published model of up to \SmallCutB{}B is above them, but our own same-size Tajik E5 model is (Section~\ref{sec:results}).
\end{enumerate}
We release both arms as \ModelName.
Our other reports adapted language models to Tajik \citep{saidzoda2026lfm,saidzoda2026qwen3}.

\section{Four Languages, One Culture}
\label{sec:languages}

Tajik is Persian and is written in a modified Cyrillic alphabet \citep{merchant2025connecting}; Kazakh, Uzbek and Kyrgyz are Turkic languages \citep{glottolog}.
The two groups share a long Turko-Persian history, in which Persian served as the written language of courts and scholarship from the Samanid period onward \citep{green2019persianate}.
Centuries of contact left a shared vocabulary: the names of the days of the week in Uzbek, Kazakh and Kyrgyz come from Persian \citep{rosenfeld1996week}, and most Uzbek surnames are of Arabic or Persian origin \citep{koziyeva2022anthroponyms}.
For this report the most relevant part of that history is the script.
Under Soviet rule the alphabets of the region were changed twice; Uzbek, for example, moved from the Arabic script to Latin and, in 1940, to Cyrillic \citep{khalid2015making}, and today it is written in both Latin and Cyrillic \citep{mansurov2021uzbek}.

\paragraph{Why one model for four languages.} This shared history is why we treat the four languages together, although earlier multilingual work groups Kazakh, Uzbek and Kyrgyz as Turkic and leaves Tajik out. To our knowledge, apart from our EmbeddingGemma model for the same four languages \citep{saidzoda2026caembgemma}, the two models of this report are the only retrieval embedders trained and evaluated for Tajik, Kazakh, Uzbek and Kyrgyz together.

\section{Related Work}
\label{sec:related}

\paragraph{Multilingual embedders.}
multilingual-e5-large-instruct \citep{wang2024me5} and BGE-M3 \citep{chen2024bgem3} are 560M embedders built on XLM-RoBERTa \citep{conneau2020unsupervised}; both cover Tajik, Kazakh, Uzbek and Kyrgyz among many languages.
MTEB and MMTEB \citep{muennighoff2023mteb,enevoldsen2025mmteb} evaluate such models across languages; for our four languages the shared retrieval task is Belebele \citep{bandarkar2024belebele} used as retrieval.

\paragraph{Central Asian retrieval.}
Resources for the Turkic Central Asian languages are growing \citep{veitsman2025recent}.
Kazakh has the KazQAD retrieval set \citep{yeshpanov2024kazqad} and a peer-reviewed benchmark for duplicates, similarity and retrieval \citep{tleubayeva2026kazakhtextduplicates}; Uzbek has a legal retrieval study that fine-tunes a retriever on expert legal questions \citep{danielyan2026uzbek}.
In a literature search of November 2026 we found no peer-reviewed Kyrgyz passage retrieval benchmark and, apart from our own reports, no published Tajik embedder; the nearest retrieval work is on Persian written in the Perso-Arabic script \citep{zinvandi2025famteb,sarmadi2025hakim}.
Several Kazakh and Uzbek embedders are shared on Hugging Face without a paper; our search was by name and tag and is not exhaustive.
For Kazakh they are the models scored in our Kazakh report \citep{saidzoda2026gemmakk}: kaz-embedder, which combines BGE-M3 and multilingual-e5-large-instruct towers, two multilingual-e5-base fine-tunes on KazQAD and two BGE-M3 fine-tunes by Darmm, and a copy of EmbeddingGemma-300M whose vocabulary was trimmed to Kazakh text (alphaedge-ai/embeddinggemma-kaz-32768), kept as in our Kazakh report.
For Uzbek they are the models scored in our Uzbek report \citep{saidzoda2026gemmauz}: e5-uz-v3, a multilingual-e5-base fine-tune on Uzbek question and passage triplets,\footnote{\url{https://huggingface.co/Dovud-Asadov/e5-uz-v3}} two small models trained on Uzbek Wikipedia and translation pairs,\footnote{\url{https://huggingface.co/sukhrobnurali/uzbek-e5-small}, \url{https://huggingface.co/sukhrobnurali/uzbek-minilm}} a ModernBERT encoder fine-tuned on legal-style questions,\footnote{\url{https://huggingface.co/Orzumurod/ModernUzBERT}} two BGE-M3 fine-tunes, one on Uzbek labour law and one on Cyrillic Uzbek only,\footnote{\url{https://huggingface.co/fitlemon/bge-m3-uz-legal-matryoshka}, \url{https://huggingface.co/Just-Bax/bge-m3-uzbek-cyrillic}} and an EmbeddingGemma-300M fine-tune on Natural Questions data, apparently translated into Uzbek.\footnote{\url{https://huggingface.co/Saidakmal/uz_embeddinggemma-300m}}
Copies of released models whose vocabulary was trimmed to Southern Uzbek in Arabic script were left out, because our Uzbek test is in Latin script.
None of these reports a Belebele score, so we scored them ourselves (Section~\ref{sec:results}).
For Kyrgyz and Tajik the same search found no retrieval embedder shared by others: only a sentence-similarity classifier, a word-level lexicon model and vocabulary-trimmed copies of released models.
Another report of ours trains a 300M EmbeddingGemma model for the same four languages on top of a Tajik model, with grounded questions \citep{saidzoda2026caembgemma}.

\paragraph{Adding languages and training on generated questions.}
Continuing a trained model on new languages risks forgetting the old ones; model merging is one alternative to joint training \citep{alexandrov2024mitigating,kunz2025family}, which we did not try.
Training retrievers on questions written by a language model goes back to InPars, Promptagator and GPL \citep{bonifacio2022inpars,dai2022promptagator,wang2022gpl}, and has been used across many languages at once \citep{thakur2024swimir}; test sets built the same way may favour systems close to the generator \citep{rahmani2024synthetic,rahmani2025bias}.
We train with the in-batch multiple-negatives loss \citep{henderson2017smartreply} with gradient caching \citep{gao2021gradcache} in sentence-transformers \citep{reimers2019sbert}, with hard negatives mined as in NV-Retriever \citep{moreira2024nvretriever}.

\section{Data and Benchmark}
\label{sec:data}

\paragraph{New-language pairs.}
Both arms use the same \NCaAll{} Central Asian pairs (Table~\ref{tab:data}), built from four sources that differ in question style:
\begin{itemize}
\item \textbf{Kazakh} (\NCaKk): questions written by our Central Asian 27B Qwen fine-tune about Kazakh source passages, with the passage as the positive. We call these grounded questions. At this stage they were not yet filtered by the checking model we used later.
\item \textbf{Uzbek, Latin script} (\NCaUzLat): title questions built from three fixed templates (for example ``X nima?'', ``What is X?'') about Uzbek Wikipedia articles, with the article's lead as the positive.
\item \textbf{Uzbek, Cyrillic script} (\NCaUzCyr): question and entry pairs from an Uzbek encyclopedia instruction set, where the question asks about the subject of the entry (``Who was X?'').
\item \textbf{Kyrgyz} (\NCaKy): title questions from three fixed templates about Kyrgyz Wikipedia articles, with the article's lead as the positive.
\end{itemize}
Table~\ref{tab:examples} in the appendix shows examples.
So in Uzbek and Kyrgyz the training questions ask what an article or entry is about (Uzbek mixes two sources: Latin title questions on Wikipedia and Cyrillic encyclopedia entries, the latter not built from templates), while in Kazakh the questions ask about content of the passage.
Before any pair was built, about one in twenty Uzbek and Kyrgyz Wikipedia articles was frozen for testing by a hash of its id (\NUzHeld{} of \NUzArticles{} Uzbek and \NKyHeld{} of \NKyArticles{} Kyrgyz articles), and Kazakh used the held-out article list of our earlier work; the pair-building script drops every pair from a held-out article and every training question whose normalised text equals a test question.
\PctCaWithNeg\% of the new pairs carry one hard negative, mined with the released BGE-M3 \citep{chen2024bgem3} from ranks 10 to 50 of the passage pool of its language, from a different article than the positive and with a score below 0.95 times that of the positive \citep{moreira2024nvretriever}.

\paragraph{The two arms.}
Arm A adds a quarter of each Tajik training set of our Tajik model and half of its English and Russian replay sets, drawn at random; arm B adds all of them (Table~\ref{tab:data}).
The Tajik pairs \citep{saidzoda2026e5} cover laws, tax documents, Wikipedia and web text, plus a small set of customer-service requests written by a language model in a simulation of our own customer-service line, which is not released; the replay comes from Natural Questions \citep{kwiatkowski2019nq}, MIRACL \citep{zhang2023miracl} and a Russian hard-negative set (ru-HNP).
The new-language pairs make up \PctACa\% of arm A and \PctBCa\% of arm B.

\begin{table}[t]\centering\footnotesize\setlength{\tabcolsep}{4pt}
\begin{tabular}{lrr}
\toprule
Part & Arm A & Arm B \\
\midrule
Kazakh, grounded questions & \NCaKk & \NCaKk \\
Uzbek Latin, title questions & \NCaUzLat & \NCaUzLat \\
Uzbek Cyrillic, encyclopedia & \NCaUzCyr & \NCaUzCyr \\
Kyrgyz, title questions & \NCaKy & \NCaKy \\
\midrule
Tajik law & \NATgLaw & \NBTgLaw \\
Tajik tax & \NATgTax & \NBTgTax \\
Tajik Wikipedia & \NATgWiki & \NBTgWiki \\
Tajik web and literature & \NATgWeb & \NBTgWeb \\
Customer service (synthetic, Tajik) & \NATgSvc & \NBTgSvc \\
\midrule
English replay & \NAReplayEn & \NBReplayEn \\
Russian replay & \NAReplayRu & \NBReplayRu \\
\midrule
Total & \NATotal & \NBTotal \\
Steps (one epoch) & \StepsA & \StepsB \\
\bottomrule
\end{tabular}
\caption{Training pairs of the two arms, as counted by the training runs. Arm A starts from our Tajik E5 model, arm B from the released multilingual-e5-large-instruct.}
\label{tab:data}
\end{table}

\paragraph{Test sets.}
\begin{itemize}
\item \textbf{Belebele} \citep{bandarkar2024belebele} in Tajik, Kazakh, Uzbek (Latin script) and Kyrgyz: \NBelTgQ{} questions per language, each to be matched to its own passage among \NBelTgCorpus{} passages in the same language, as in the Belebele retrieval task of MMTEB \citep{enevoldsen2025mmteb}. The dataset is fully parallel, so the four languages share one set of questions. It is the only test not produced by us.
\item \textbf{Title-question sets} in Uzbek and Kyrgyz: \NTitleUzQ{} questions each about held-out articles, built from the same templates as the training pairs (all \NTitleUzTemplated{} Uzbek questions match a training template), over \NTitleUzCorpus{} article leads.
\item \textbf{Grounded-question sets}: \NWikiKkQ{} Kazakh questions about held-out articles, and Uzbek and Kyrgyz sets built later in the same way, after these models were trained, from the same held-out article lists; \NWikiUzLat{} of the \NWikiUzQ{} Uzbek questions are in Latin script.
\item \textbf{Tajik}: the law (\NLawQ{} questions over \NLawCorpus{} chunks), tax (\NTaxQ) and Wikipedia (\NWikiQ) sets of our Tajik report \citep{saidzoda2026e5}, and Russian and English Belebele to check the replay languages.
\end{itemize}
We report recall@1 and recall@10, with 95\% bootstrap intervals for recall@10 (1,000 resamples over questions, passages fixed; Belebele has several questions per passage, so these intervals are somewhat too narrow).
The result files hold no intervals for recall@1 and no per-question ranks, so we cannot run paired tests.
All models are scored with the same script in bfloat16; the E5 models get the instruction of multilingual-e5-large-instruct on queries, and BGE-M3 no prompt.

\section{Training Recipe}
\label{sec:recipe}

Both arms use the recipe of our Tajik model \citep{saidzoda2026e5} unchanged: full fine-tuning with the cached multiple-negatives ranking loss (in-batch negatives plus the mined negative, scale 20, gradient-caching mini-batch 64), global batch 512, learning rate $2\times10^{-5}$ with linear decay and 5\% warm-up, one epoch, sequences up to 512 tokens, seed 42, fp32 with TF32 matrix multiplication, and the E5 instruction on queries only.
Each batch is drawn from one part of the training set, parts are sampled in proportion to their size, and no text appears twice in a batch.
The training pairs as counted by the runs are \ArmsMatch{} to Table~\ref{tab:data}.

The only differences are the starting point and the data.
Arm A starts from our Tajik model and takes \StepsA{} steps; arm B starts from the released model and takes \StepsB{} steps, \StepRatio{} times as many.
Counting the \StepsTg{} steps of the Tajik model itself, the path to arm A is \StepsAPlusTg{} steps, so arm A needs fewer steps only when the Tajik model already exists, as it did for us.
Each arm ran on its own H100 GPU of a shared server, so we compare cost by steps, not by time.

\begin{figure}[t]\centering
\includegraphics[width=0.9\columnwidth]{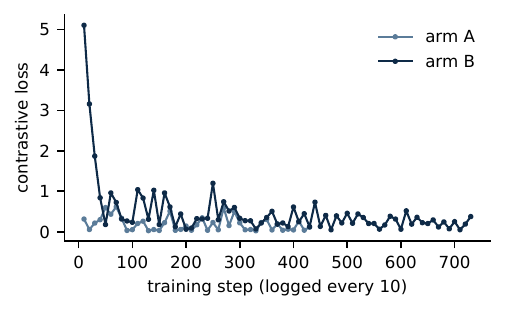}
\caption{Training loss of the two arms, logged every 10 steps.}
\label{fig:loss}
\end{figure}

The logged loss, one batch every 10 steps, is shown in Figure~\ref{fig:loss}.
Arm A starts at \LossAFirst{} because it starts from a trained retriever, and arm B starts at \LossBFirst{} and falls quickly; later values are not comparable between the arms or between steps, since each logged batch comes from one part of the training set.

\paragraph{An earlier run that included Kazakh.}
Before the Tajik model existed, a first E5 run on the Tajik pairs plus the Kazakh pairs was stopped after we decided to train the first model on Tajik only; its loss log ends at step \AbortLastStep{} of \AbortTotalSteps{} (the run notes say about step 150), its checkpoint was never evaluated, and we mention it only so that the record is complete.

\section{Results}
\label{sec:results}

\paragraph{Arm A against arm B.}
We could not distinguish the two arms.
On all \ABSetCount{} test sets their recall@10 intervals overlap, and the largest difference in recall@10 is \ABMaxDiffRten{} points.
At recall@1, which has no intervals, they differ by at most \ABMaxDiffRone{} points in either direction (Tables~\ref{tab:tajik}, \ref{tab:wiki} and~\ref{tab:belebele}).
On an older Kazakh Wikipedia set not reported in the tables, arm B is \ABOldWikiKkRoneAbs{} points ahead at recall@1 (\ArmBOldWikiKkRone{} against \ArmAOldWikiKkRone), with recall@10 intervals that \ABOldWikiKkOverlap{} (\ArmBOldWikiKkRten{} and \ArmAOldWikiKkRten).
Arm B saw four times as many Tajik pairs and twice the replay, and this did not show in Tajik or in the replay languages.
We have one seed per arm, so a small real difference could be hidden by the noise; what the data show is that neither way was measurably better.

\paragraph{Tajik is kept.}
\begin{table}[t]\centering\footnotesize\setlength{\tabcolsep}{3.5pt}
\begin{tabular}{lrrr}
\toprule
Test set & Tajik E5 & Arm A & Arm B \\
\midrule
\multicolumn{4}{l}{\emph{Recall@10}} \\
Tajik law & \EfTgLawRten & \ArmALawRten & \ArmBLawRten \\
Tajik tax & \EfTgTaxRten & \ArmATaxRten & \ArmBTaxRten \\
Tajik Wikipedia & \EfTgWikiRten & \ArmAWikiRten & \ArmBWikiRten \\
Belebele Tajik & \EfTgBelTgRten & \ArmABelTgRten & \ArmBBelTgRten \\
Belebele Russian & \EfTgRuRten & \ArmARuRten & \ArmBRuRten \\
Belebele English & \EfTgEnRten & \ArmAEnRten & \ArmBEnRten \\
\midrule
\multicolumn{4}{l}{\emph{Recall@1}} \\
Tajik law & \EfTgLawRone & \ArmALawRone & \ArmBLawRone \\
Belebele Russian & \EfTgRuRone & \ArmARuRone & \ArmBRuRone \\
Belebele English & \EfTgEnRone & \ArmAEnRone & \ArmBEnRone \\
\bottomrule
\end{tabular}
\caption{Tajik and the replay languages (percent): our Tajik E5 model (the starting point of arm A) and the two arms.}
\label{tab:tajik}
\end{table}

Table~\ref{tab:tajik} compares the arms with the Tajik model that arm A started from.
Tajik law recall@10 is \ArmALawRten{} and \ArmBLawRten{} against \EfTgLawRten, tax \ArmATaxRten{} and \ArmBTaxRten{} against \EfTgTaxRten{} (on \NTaxQ{} questions), Wikipedia \ArmAWikiRten{} and \ArmBWikiRten{} against \EfTgWikiRten, and Tajik Belebele \ArmABelTgRten{} and \ArmBBelTgRten{} against \EfTgBelTgRten, all with overlapping intervals.
Russian recall@10 is \ArmARuRten{} and \ArmBRuRten{} and English \ArmAEnRten{} and \ArmBEnRten, against \EfTgRuRten{} and \EfTgEnRten{} for the Tajik model.
For arm A, a quarter of the Tajik pairs was enough to keep Tajik over one more epoch.

\paragraph{The new languages on generated test sets.}
\begin{table*}[t]\centering\small
\begin{tabular}{lrrrrrrr}
\toprule
& \multicolumn{2}{c}{Title questions} & \multicolumn{3}{c}{Grounded questions} & \multicolumn{2}{c}{Tajik} \\
Model & Uzbek & Kyrgyz & Kazakh & Uzbek & Kyrgyz & Law R@10 & Tax R@10 \\
\midrule
multilingual-e5-large-instruct & \EfiveTitleUzRone & \EfiveTitleKyRone & \EfiveWikiKkRone & \EfiveWikiUzRone & \EfiveWikiKyRone & \EfiveLawRten & \EfiveTaxRten \\
Saidzoda-Tajik-E5-Large & \EfTgTitleUzRone & \EfTgTitleKyRone & \EfTgWikiKkRone & \EfTgWikiUzRone & \EfTgWikiKyRone & \EfTgLawRten & \EfTgTaxRten \\
Arm A (on top of Tajik) & \ArmATitleUzRone & \ArmATitleKyRone & \ArmAWikiKkRone & \ArmAWikiUzRone & \ArmAWikiKyRone & \ArmALawRten & \ArmATaxRten \\
Arm B (from the base) & \ArmBTitleUzRone & \ArmBTitleKyRone & \ArmBWikiKkRone & \ArmBWikiUzRone & \ArmBWikiKyRone & \ArmBLawRten & \ArmBTaxRten \\
\bottomrule
\end{tabular}
\caption{Generated test sets (percent). The first five columns are recall@1 on Wikipedia questions about held-out articles: the title questions use the same templates as the uz and ky training pairs, the grounded questions were written by a language model about a passage (\NWikiKkQ{} questions per set). The last two columns are Tajik law (\NLawQ{} questions) and tax (\NTaxQ) at recall@10. BGE-M3 was not scored on these Wikipedia sets.}
\label{tab:wiki}
\end{table*}

On the title-question sets, built like the Uzbek and Kyrgyz training pairs, recall@1 rises from \EfTgTitleUzRone{} to \ArmATitleUzRone{} in Uzbek and from \EfTgTitleKyRone{} to \ArmATitleKyRone{} in Kyrgyz for arm A (Table~\ref{tab:wiki}).
These sets were already near the ceiling for the Tajik model and the released model, and they match the training templates, so the gain says little about general retrieval.
On the grounded-question sets the picture is mixed: arm A is \AVsTgWikiUzRoneAbs{} points above the Tajik model in Uzbek, level in Kazakh (\ArmAWikiKkRone{} against \EfTgWikiKkRone) and \AVsTgWikiKyRoneAbs{} points below in Kyrgyz, all with overlapping recall@10 intervals.

\paragraph{Belebele.}
\begin{table*}[t]\centering\small
\begin{tabular}{lrrrrr}
\toprule
Model & Tajik & Kazakh & Uzbek & Kyrgyz & Mean \\
\midrule
multilingual-e5-large-instruct & \EfiveBelTgRone & \EfiveBelKkRone & \EfiveBelUzRone & \EfiveBelKyRone & \EfiveBelMeanRone \\
BGE-M3 & \BgeBelTgRone & \BgeBelKkRone & \BgeBelUzRone & \BgeBelKyRone & \BgeBelMeanRone \\
\midrule
Saidzoda-Tajik-E5-Large & \EfTgBelTgRone & \EfTgBelKkRone & \EfTgBelUzRone & \EfTgBelKyRone & \EfTgBelMeanRone \\
Arm A (on top of Tajik) & \ArmABelTgRone & \ArmABelKkRone & \ArmABelUzRone & \ArmABelKyRone & \ArmABelMeanRone \\
Arm B (from the base) & \ArmBBelTgRone & \ArmBBelKkRone & \ArmBBelUzRone & \ArmBBelKyRone & \ArmBBelMeanRone \\
\midrule
EmbeddingGemma, Tajik & \GemTgBelTgRone & \GemTgBelKkRone & \GemTgBelUzRone & \GemTgBelKyRone & \GemTgBelMeanRone \\
EmbeddingGemma, four languages & \GemBelTgRone & \GemBelKkRone & \GemBelUzRone & \GemBelKyRone & \GemBelMeanRone \\
\bottomrule
\end{tabular}
\caption{Belebele retrieval, recall@1 in percent: each of the \NBelTgQ{} questions per language (the same parallel questions in every language) must find its own passage among \NBelTgCorpus{} passages in the same language. The last two rows are our later 300M EmbeddingGemma models (Tajik, and four languages trained on top of it with grounded questions), shown for reference only: they differ from the E5 models in size, pretraining and data.}
\label{tab:belebele}
\end{table*}

\begin{figure}[t]\centering
\includegraphics[width=\columnwidth]{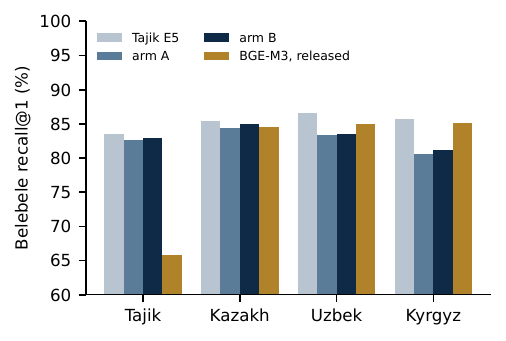}
\caption{Belebele recall@1 per language: our Tajik E5 model, the two arms, and the released BGE-M3. The axis starts at \FOneAxisMin.}
\label{fig:bel}
\end{figure}

On Belebele, the one test not written by us, neither arm improves on the Tajik model at recall@1 in any language (Table~\ref{tab:belebele}, Figure~\ref{fig:bel}).
At recall@1 arm A is \AVsTgBelKkRoneAbs{} points below the Tajik model in Kazakh, \AVsTgBelUzRoneAbs{} in Uzbek and \AVsTgBelKyRoneAbs{} in Kyrgyz, and arm B \BVsTgBelKkRoneAbs, \BVsTgBelUzRoneAbs{} and \BVsTgBelKyRoneAbs; at recall@10 all these differences are inside the intervals.
The Tajik model itself, trained on Tajik with English and Russian replay only, is at or slightly above the released multilingual-e5-large-instruct in the three Turkic languages (\EfTgBelKkRone, \EfTgBelUzRone{} and \EfTgBelKyRone{} against \EfiveBelKkRone, \EfiveBelUzRone{} and \EfiveBelKyRone, without intervals at recall@1), and training on the new languages did not raise Belebele recall@1 further.
We discuss a likely reason in Section~\ref{sec:discussion}.

\paragraph{Against the released models.}
\label{sec:released}
On Kazakh, Uzbek and Kyrgyz Belebele the released BGE-M3 scores \BgeBelKkRone, \BgeBelUzRone{} and \BgeBelKyRone{} at recall@1: level with the arms in Kazakh and \BVsBgeBelUzRoneAbs{} to \AVsBgeBelUzRoneAbs{} points above them in Uzbek and \BVsBgeBelKyRoneAbs{} to \AVsBgeBelKyRoneAbs{} in Kyrgyz, with recall@10 intervals that overlap. On Tajik Belebele both arms are far above BGE-M3 (\ArmABelTgRone{} and \ArmBBelTgRone{} against \BgeBelTgRone) but close to multilingual-e5-large-instruct (\EfiveBelTgRone), and on Tajik law the released multilingual-e5-large-instruct and BGE-M3 reach \EfiveLawRten{} and \BgeLawRten{} recall@10 against \ArmALawRten{} and \ArmBLawRten; the law test is in-domain for our models and generated by our own model, so this gap favours them.
So the arms are better than the released models on Tajik law and better than BGE-M3 on Tajik Belebele, and not better in the other three languages.
To check our scoring, we compared it with the published MTEB results of multilingual-e5-large-instruct and BGE-M3 on the same-language Belebele retrieval subsets (Table~\ref{tab:mteb}).\footnote{\url{https://github.com/embeddings-benchmark/results}, files \texttt{BelebeleRetrieval.json}, read 6 and 18 November 2026.}
Our recall@1 values are within \MtebMaxDiff{} points of the published ones in all eight model and language pairs.

\paragraph{Against all published models.}
\begin{table*}[t]\centering\small
\begin{tabular}{lrrrrlr}
\toprule
Language & Arm A & Arm B & Above both arms & of them $\le$\SmallCutB{}B & Highest published & R@1 \\
\midrule
Tajik & \ArmABelTgRone & \ArmBBelTgRone & \NMtebAboveTg & \NMtebAboveSmallTg & google/gemini-embedding-001 & \MtebTopTgRone \\
Kazakh & \ArmABelKkRone & \ArmBBelKkRone & \NMtebAboveKk & \NMtebAboveSmallKk & Mira190/Euler-Legal-Embedding-V1 & \MtebTopKkRone \\
Uzbek & \ArmABelUzRone & \ArmBBelUzRone & \NMtebAboveUz & \NMtebAboveSmallUz & google/gemini-embedding-001 & \MtebTopUzRone \\
Kyrgyz & \ArmABelKyRone & \ArmBBelKyRone & \NMtebAboveKy & \NMtebAboveSmallKy & google/gemini-embedding-001 & \MtebTopKyRone \\
\bottomrule
\end{tabular}
\caption{Our two arms (recall@1 in percent, scored by us) against the published MTEB scores of all \NMtebModels{} models on each same-language Belebele retrieval subset (results repository commit \MtebCommit). Above both arms: published models whose recall@1 is higher than that of the better arm; of them: those with a published count of \SmallCutB{}B parameters or fewer (our arms have \ArmParamsM{}M). Models without a parameter count in the MTEB metadata are not counted as small, so that column is a lower bound. Our scoring of released models is within \MtebMaxDiff{} points of their published recall@1 (Table~\ref{tab:mteb}).}
\label{tab:published}
\end{table*}

Table~\ref{tab:published} places the arms among all published MTEB scores on the four same-language Belebele subsets.
Of the \NMtebModels{} models with a published score, the number above the better arm at recall@1 is \NMtebAboveTg{} in Tajik, \NMtebAboveKk{} in Kazakh, \NMtebAboveUz{} in Uzbek and \NMtebAboveKy{} in Kyrgyz; the highest reach \MtebTopMinRone{} to \MtebTopMaxRone, and are built on language models of several billion parameters or are closed models behind an API.
In Tajik and Kazakh no model with a published count of up to \SmallCutB{}B parameters is above the arms.
In Uzbek two are, both released models of about \ArmParamsM{}M: \SmallAboveUzList; the first is the model arm B started from.
In Kyrgyz \NMtebAboveSmallKy{} are: \SmallAboveKyList.
Some models above the arms publish no parameter count (\NMtebAboveNoSizeMin{} to \NMtebAboveNoSizeMax{} per language), so the counts of small models above them are lower bounds.
So the arms are not the strongest embedders of their size in Uzbek and Kyrgyz.
In Tajik and Kazakh no published MTEB model of up to \SmallCutB{}B parameters is above them, but this is not a lead in their size class. In Kazakh the arms are only \MtebBgeKkBelowAAbs{} to \MtebBgeKkBelowBAbs{} points above the published BGE-M3 score (\MtebBgeBelKkRone), less than the agreement of the two sources, and our own scoring puts BGE-M3 level with the arms; and our Tajik E5 model, of the same size and already published, is above both arms in all four languages (\EfTgBelTgRone, \EfTgBelKkRone, \EfTgBelUzRone{} and \EfTgBelKyRone; Table~\ref{tab:belebele}).
The table mixes published scores and our own scoring of our models; for the released models we rescored, the two differ by at most \MtebMaxDiff{} points (Table~\ref{tab:mteb}).

\paragraph{Against Kazakh and Uzbek embedders shared on Hugging Face.}
\begin{table*}[t]\centering\small
\begin{tabular}{lrrrrr}
\toprule
Model & Parameters & R@1 & R@10 & 95\% interval & nDCG@10 \\
\midrule
\multicolumn{6}{l}{\emph{Kazakh Belebele}} \\
BekbolatShanakbay/kaz-embedder & 1.70B & 86.0 & 96.2 & [94.8, 97.4] & 91.2 \\
\textbf{Arm B, from the base (ours)} & 0.56B & \ArmBBelKkRone & \ArmBBelKkRten & [\ArmBBelKkLo, \ArmBBelKkHi] & 90.9 \\
\textbf{Arm A, on top of Tajik (ours)} & 0.56B & \ArmABelKkRone & \ArmABelKkRten & [\ArmABelKkLo, \ArmABelKkHi] & 90.4 \\
Darmm/darmm-embedding-multilingual & 0.57B & 81.0 & 94.9 & [93.3, 96.3] & 88.0 \\
shyngys879/kazakh-e5-rag-embedding & 0.28B & 72.6 & 91.6 & [89.7, 93.3] & 81.9 \\
Nurlykhan/kazembed-v5 & 0.28B & 69.0 & 87.9 & [85.7, 90.0] & 78.2 \\
Darmm/darmm-embed-kazakh-v2 & 0.57B & 64.3 & 85.9 & [83.6, 88.1] & 74.7 \\
alphaedge-ai/embeddinggemma-kaz-32768\textsuperscript{c} & 0.13B & 57.8 & 74.3 & [71.4, 77.1] & 66.0 \\
\quad BAAI/bge-m3 (released, check) & 0.57B & 83.8 & 95.8 & [94.4, 97.1] & 90.0 \\
\quad google/embeddinggemma-300m (released, check) & 0.31B & 60.7 & 76.7 & [73.7, 79.6] & 68.5 \\
\midrule
\multicolumn{6}{l}{\emph{Uzbek Belebele}} \\
fitlemon/bge-m3-uz-legal-matryoshka & 0.57B & 83.9 & 95.4 & [93.9, 96.8] & 89.9 \\
\textbf{Arm B, from the base (ours)} & 0.56B & \ArmBBelUzRone & \ArmBBelUzRten & [\ArmBBelUzLo, \ArmBBelUzHi] & 90.0 \\
\textbf{Arm A, on top of Tajik (ours)} & 0.56B & \ArmABelUzRone & \ArmABelUzRten & [\ArmABelUzLo, \ArmABelUzHi] & 89.9 \\
Dovud-Asadov/e5-uz-v3 & 0.28B & 79.6 & 94.7 & [93.0, 96.1] & 87.4 \\
sukhrobnurali/uzbek-e5-small\textsuperscript{a} & 0.12B & 72.0 & 89.0 & [86.9, 91.0] & 80.5 \\
Just-Bax/bge-m3-uzbek-cyrillic\textsuperscript{b} & 0.57B & 51.8 & 82.4 & [79.9, 84.9] & 66.7 \\
Orzumurod/ModernUzBERT & 0.15B & 47.6 & 76.9 & [74.0, 79.6] & 61.8 \\
Saidakmal/uz\_embeddinggemma-300m & 0.31B & 45.7 & 72.1 & [69.1, 75.0] & 58.6 \\
sukhrobnurali/uzbek-minilm\textsuperscript{a} & 0.12B & 34.8 & 63.0 & [59.9, 66.0] & 48.2 \\
\quad BAAI/bge-m3 (released, check) & 0.57B & 84.8 & 96.1 & [94.9, 97.3] & 90.7 \\
\quad google/embeddinggemma-300m (released, check) & 0.31B & 59.3 & 77.2 & [74.4, 79.9] & 68.0 \\
\bottomrule
\end{tabular}
\caption{Kazakh and Uzbek embedders shared on Hugging Face (percent). They were scored with our scoring code on the same Belebele question and passage files as our arms, in two runs on one \ColabGpuKk{} GPU (Kazakh, then Uzbek); our arms were scored on our server. Two released models were scored in both places and agree within \ColabMaxAnchorDiff{} points of recall@1, so smaller differences between the arms and the shared models are not meaningful. Each shared model is used as its card prescribes. \textsuperscript{a}~The model card lists FLORES+ dev among the training data, and Belebele passages are drawn from FLORES, so the test passages may have been seen in training. \textsuperscript{b}~Trained on Cyrillic Uzbek only; the Uzbek test is in Latin script. \textsuperscript{c}~A copy of EmbeddingGemma-300M whose vocabulary was trimmed to Kazakh text, without retrieval training; kept as in our Kazakh report. Intervals: 95\% bootstrap intervals for recall@10. We found no Tajik or Kyrgyz retrieval embedders to score.}
\label{tab:community}
\end{table*}

Language-specific embedders shared on Hugging Face are not in MTEB, so we scored them ourselves (Table~\ref{tab:community}): \NCommKk{} Kazakh and \NCommUz{} Uzbek models (Section~\ref{sec:related}), each on our Belebele set of its language, in two runs on one \ColabGpuKk{} GPU, while the arms were scored on our server.
Two released models scored in both places differ by at most \ColabMaxAnchorDiff{} points of recall@1, so the two sources can be compared, but differences of that size between them are not meaningful.
In Kazakh both arms are ahead of \NCommKkBelowArms{} of the \NCommKk{} models; kaz-embedder, with separate towers and \KazEmbParamsM{}M parameters in total, scores higher than both (\KazEmbRone{} at recall@1, \ArmBVsKazEmbRoneAbs{} points above arm B), with recall@10 intervals that \ArmBVsKazEmbOverlap{} with the arms'.
The nearest model of a similar size, a BGE-M3 fine-tune (\DarmmMultiRone), is \ArmAVsDarmmMultiRoneAbs{} points below arm A, with overlapping recall@10 intervals; the two multilingual-e5-base fine-tunes are at least \ArmAVsKkEfiveRagRoneAbs{} points below, with intervals that \ArmAVsKkEfiveRagOverlap.
In Uzbek both arms are ahead of \NCommUzBelowArms{} of the \NCommUz{} models.
The BGE-M3 fine-tune on labour law is level with them (\UzBgeLegalRone, \ArmBVsUzBgeLegalRoneAbs{} points above arm B).
e5-uz-v3, a multilingual-e5-base model with \UzEfiveDovudParamsM{}M parameters, half the size of the arms, is \ArmAVsUzEfiveDovudRoneAbs{} points below arm A at recall@1 (\UzEfiveDovudRone), with recall@10 intervals that \ArmAVsUzEfiveDovudOverlap, so the arms are not clearly ahead of it; its card does not name the source of its training data, so overlap with Belebele cannot be ruled out.
The smaller e5-small model is \ArmAVsUzEfiveSmallRoneAbs{} points below arm A, although its card lists FLORES development sentences among its training data and the Belebele passages come from FLORES, so it may have seen the test passages (both sukhrobnurali models).
The BGE-M3 model trained on Cyrillic Uzbek only (\UzBgeCyrRone) is tested here in Latin script, which it was not built for.
Our Uzbek test writes the letters o' and g' with a plain apostrophe; models trained on text that writes them with the modifier letter turned comma may be slightly handicapped, and we did not fold the two.

\begin{table}[t]\centering\footnotesize\setlength{\tabcolsep}{3pt}
\begin{tabular}{lrrrr}
\toprule
Model & tg & kk & uz & ky \\
\midrule
mE5-large-instruct, MTEB & \MtebEfiveBelTgRone & \MtebEfiveBelKkRone & \MtebEfiveBelUzRone & \MtebEfiveBelKyRone \\
\quad ours & \EfiveBelTgRone & \EfiveBelKkRone & \EfiveBelUzRone & \EfiveBelKyRone \\
BGE-M3, MTEB & \MtebBgeBelTgRone & \MtebBgeBelKkRone & \MtebBgeBelUzRone & \MtebBgeBelKyRone \\
\quad ours & \BgeBelTgRone & \BgeBelKkRone & \BgeBelUzRone & \BgeBelKyRone \\
\bottomrule
\end{tabular}
\caption{Recall@1 (percent) of the two released models on the same-language Belebele retrieval subsets as published in the MTEB results repository (MTEB) and as scored by us (ours). mE5 is multilingual-e5-large-instruct.}
\label{tab:mteb}
\end{table}

\section{Discussion}
\label{sec:discussion}

\paragraph{Possible causes of the Belebele drop.}
The arms improve on test questions shaped like their training questions and lose first-hit accuracy on Belebele in Uzbek and Kyrgyz (\AVsTgBelUzRoneAbs{} and \AVsTgBelKyRoneAbs{} points for arm A); at recall@10 the drops are \AVsTgBelUzRtenAbs{} and \AVsTgBelKyRtenAbs{} points, inside the intervals.
The Kazakh drop (\AVsTgBelKkRoneAbs) is of the size of the noise, and since Belebele is parallel, the three languages test the same questions, so the drops are not independent observations.
We see three possible causes and tested none of them.
First, question style: \PctATitle\% of arm A's pairs are Uzbek and Kyrgyz questions that ask what an article or entry is about; such questions can be answered by matching the title, while Belebele asks reading-comprehension questions.
Second, dilution: the new pairs make up \PctACa\% of arm A and \PctBCa\% of arm B, so the Tajik training that had lifted the Turkic Belebele scores may simply have been weakened.
Third, domain: the new pairs are Wikipedia and encyclopedia text, while Belebele passages are news and travel texts.
Language is also confounded with question style, script and source, and the Kazakh pairs were not filtered by our checking model.

\paragraph{A separate run does not contradict this.}
In another report \citep{saidzoda2026caembgemma} we trained a 300M EmbeddingGemma model for the four languages on top of a Tajik EmbeddingGemma model \citep{saidzoda2026gemmatg}, with grounded Uzbek and Kyrgyz questions and title questions making up \PctGemTitle\% of its pairs.
There, adding the new languages raised Belebele recall@1 over the Tajik starting model by \GemVsGemTgBelUzRoneAbs{} points in Uzbek and \GemVsGemTgBelKyRoneAbs{} in Kyrgyz (last rows of Table~\ref{tab:belebele}).
This is not a test of question style: that Tajik model started \TgVsGemTgBelUzRoneAbs{} and \TgVsGemTgBelKyRoneAbs{} points below our Tajik E5 model, so it had much more room to gain; Kazakh, grounded in both runs, gained most (\GemVsGemTgBelKkRoneAbs); and the final Gemma model is still \GemVsBBelUzRoneAbs{} and \GemVsBBelKyRoneAbs{} points below arm B.
The test that would decide it, this E5 recipe with grounded Uzbek and Kyrgyz questions, has not been run.

\paragraph{Which arm to use.}
When a Tajik model already exists, arm A reaches results we could not distinguish from arm B's in \StepsA{} steps instead of \StepsB; when starting from nothing, arm B is the shorter path (\StepsB{} steps against \StepsAPlusTg{} for the Tajik model plus arm A).
For Kazakh, Uzbek and Kyrgyz reading-style questions, neither arm beats the released BGE-M3 or our Tajik E5 model, so their value is in having one model that is strong in Tajik and close to the released models in the other three languages: within the recall@10 intervals, but up to \AVsBgeBelKyRoneAbs{} points behind BGE-M3 at recall@1 (arm A, Kyrgyz).
Against all published scores, \NMtebAboveKk{} to \NMtebAboveKy{} models are above the better arm per language; \NMtebAboveSmallUz{} of them with a published size up to \SmallCutB{}B in Uzbek and \NMtebAboveSmallKy{} in Kyrgyz, none in Tajik, and none in Kazakh, where the arms' margin over BGE-M3 is within the agreement of published and our own scores (Table~\ref{tab:published}); our own Tajik E5 model of the same size is above both arms in all four languages.
Among the Kazakh and Uzbek embedders shared on Hugging Face, the arms lead most, but one model per language scores higher at recall@1, within overlapping recall@10 intervals, and a half-size Uzbek E5-base model is not clearly behind (Table~\ref{tab:community}).
We did not measure speed or memory against any of these models.

\section{Release}
\label{sec:release}

\paragraph{What we release.}
Both arms are on the Hugging Face Hub as one repository, \texttt{Tohirju/\allowbreak\ModelName}, with the two models in the subfolders \texttt{armA} and \texttt{armB}, in sentence-transformers format, together with their training logs and the result files behind every score in this report.
Access is given on request: the repository is public, and each request is approved by us.
The training pairs and the code are available on request; the customer-service pairs are not released.

\paragraph{Licence.}
The starting model, multilingual-e5-large-instruct, is released under the MIT licence, and its notice is kept with our weights.
Our models are offered under the Saidzoda model licence: organisations with revenue need a paid licence, while startups and individuals without revenue may use them free of charge until they earn from them.
Access requests go through \texttt{ai.saidzoda.com/access}.

\paragraph{How to use it.}
Load either subfolder with sentence-transformers, put the instruction of multilingual-e5-large-instruct in front of each question, encode passages without an instruction, and rank passages by cosine similarity, with inputs of up to 512 tokens.
Retrieved text should be checked before an answer reaches a user.

\section{Conclusion}

We could not distinguish training on top of an existing Tajik embedder from training the base model on all four languages at once on any of the test sets we report, so the first way, with fewer steps, is the one to use when a Tajik model exists.
Both kept Tajik, and both gained on Wikipedia test sets built like their training questions, but neither improved Belebele in Kazakh, Uzbek or Kyrgyz over the Tajik model, and in Uzbek and Kyrgyz first-hit accuracy fell by a few points.
Against all \NMtebModels{} models with a published MTEB Belebele score, \NMtebAboveKk{} to \NMtebAboveKy{} are above the better arm per language, among them released models of the same size in Uzbek and Kyrgyz; in Tajik and Kazakh none of that size is above them, but in Kazakh BGE-M3 is within a point, and our own same-size Tajik E5 model is above both arms in all four languages. Of the Kazakh and Uzbek embedders shared on Hugging Face that we scored, one per language scores higher at recall@1, within overlapping recall@10 intervals.
The title questions used for those two languages are one possible cause, alongside the smaller Tajik share and the change of domain; a run with grounded questions on this model would test the first.

\section*{Limitations}

\paragraph{Generated test questions.}
The title-question and grounded-question sets and the Tajik law, tax and Wikipedia sets were written by us or by language models from the same family as the training questions, so their scores are upper bounds; the title-question sets even use the training templates.
Belebele is independent, but it consists of reading-comprehension questions about short news and travel texts, and it is fully parallel across languages, so the four languages are not independent samples.

\paragraph{Statistics.}
The intervals are per-model bootstrap intervals for recall@10 that resample questions only; we have no paired tests and no intervals for recall@1, and the Belebele drops we discuss are recall@1 point estimates of a few points.
Each arm was trained once, with one seed.
The tax set has only \NTaxQ{} questions.

\paragraph{Comparisons with other models.}
Other models enter through their published MTEB scores, which come from several MTEB versions; we rescored only two released models in four languages, and we cannot rule out that some published models saw Belebele-like data in training.
The Kazakh and Uzbek models shared on Hugging Face were scored in separate runs on a different GPU; two released models reproduce within \ColabMaxAnchorDiff{} points, so differences of that size between those runs and ours are not meaningful.
Each shared model was used as its card prescribes, and another prompt choice could change its score; kaz-embedder was scored only through its retrieval towers.
Our search for shared models was by name and tag and may have missed models.

\paragraph{Confounds.}
The three new languages have about the same number of pairs, but they differ in question style, script and source at the same time (Kazakh grounded questions in Cyrillic; Uzbek Latin title questions and Cyrillic encyclopedia entries; Kyrgyz title questions in Cyrillic), so no explanation of the Belebele drop is isolated.
The arms differ in starting point and in the amount of Tajik and replay data at once.
The negatives were mined with the released BGE-M3.

\paragraph{Scope.}
We tested retrieval only, with inputs up to 512 tokens and bfloat16 scoring.
Nearly all Uzbek test questions, and all of Uzbek Belebele, are in Latin script, so Cyrillic Uzbek is effectively untested, although part of the training data is Cyrillic.
We report no latency, because the timings in our result files were measured on a shared, busy server.
The customer-service training pairs are not released, so that part of the training data cannot be reproduced by others.

\section*{Use of AI Assistants}

We used AI assistants (Anthropic Claude models) to write data-processing, training and analysis scripts, to search for and check references, and to draft parts of the text.
Part of the training and test questions were generated by our own language models, as described in Section~\ref{sec:data}.
The authors designed the study, ran the training, checked every number against the recorded files, and take full responsibility for the content.
Every number in this report is generated by a script from logged files, and each reference was checked against its arXiv, ACL Anthology or DOI record.
AI assistants are not authors.

\section*{Acknowledgements}

We thank NVIDIA for access to the NVIDIA Inception programme, through which the training compute for this work was provided.

\bibliography{refs}
\bibliographystyle{acl_natbib}

\appendix
\section{Example Questions}
\begin{table*}[t]\centering\small
\begin{tabular}{lp{0.42\textwidth}p{0.36\textwidth}}
\toprule
Source & Question & English gloss \\
\midrule
Training, Uzbek title & Qaxbaş nima? & What is Qaxbaş? \\
Training, Uzbek encyclopedia & \tj{Саккиз ким бўлган}? & Who was Sakkiz? \\
Training, Kyrgyz title & \tj{Каргыш ырлары деген эмне}? & What are curse songs? \\
Test, Uzbek title & Huquqbuzarlik nima? & What is an offence? \\
Test, Uzbek grounded & Pol Genri Dyuks qayerda va qachon tavallud topgan? & Where and when was Paul Henry Dukes born? \\
\bottomrule
\end{tabular}
\caption{Example questions, exactly as in the files. The English glosses are ours.}
\label{tab:examples}
\end{table*}

\end{document}